\documentclass[a4paper,fleqn]{cas-sc}

\usepackage[authoryear]{natbib}
\usepackage{graphicx}
\usepackage{booktabs}
\usepackage{amsmath}
\usepackage{xcolor}
\usepackage{url}

\shorttitle{Argument-structured retrieval for sedimentology literature}

\shortauthors{Wu et al.}

\begin{document}
\let\WriteBookmarks\relax
\def\floatpagepagefraction{1}
\def\textpagefraction{.001}

\title[mode=title]{Argument-structured retrieval for sedimentology literature:
a Toulmin knowledge graph and a controlled six-condition evaluation}

\author[1]{Yixin Wu}
\fnmark[1]
\ead{}
\credit{Conceptualization, Methodology, Software, Writing -- original draft}

\affiliation[1]{organization={College of Computer Science and Cyber Security (Pilot Software College)},
            addressline={},
            city={Chengdu},
            postcode={610059},
            state={},
            country={China}}

\author[2]{Haipeng Li}
\cormark[1]
\fnmark[2]
\ead{}
\credit{Data curation, Validation, Writing -- review and editing}

\affiliation[2]{organization={Institute of Sedimentary Geology},
            addressline={},
            city={Chengdu},
            postcode={610059},
            state={},
            country={China}}

\author[1]{Jin Ning}
\fnmark[1]
\ead{}
\credit{Supervision, Writing -- review and editing}

\cortext[1]{Corresponding author}

\begin{abstract}
Sedimentological interpretations are argumentative: a paper asserts that a facies
association records a particular process, supports the assertion with field, core or
experimental evidence, and often disagrees with earlier work. Literature search returns
passages, not arguments, and a general-purpose language model asked the same question
answers fluently while silently inventing or misattributing the underlying evidence, a failure mode familiar from hallucination studies~\citep{ji2023survey}. We
build, from 47 sedimentology and stratigraphy documents, a knowledge base that stores
both entity-level knowledge (15{,}961 entities, 24{,}765 relations) and an argument
layer of 1{,}470 Toulmin-style claims with 2{,}144 evidence spans, of which 97.5\% are
matched verbatim to the source text, plus 1{,}805 cross-paper stance judgements
(292 supporting, 44 contradictory). We then evaluate six retrieval conditions that
differ only in what is placed in the context window: no context, text chunks, chunks
plus graph, chunks plus graph plus claims, chunks plus claims, and an oracle that
receives the evidence known to be relevant. Forty cross-paper questions in five
categories are answered by a locally served 27B model and scored blind by an independent
LLM judge whose re-rating correlation is $r=0.94$. Closed-book answers contain at least
one factual error in 75\% of cases despite near-identical length and coverage. Adding a
graph raises the score from 7.00 to 7.90 (of 15) and adding the claim layer to 8.75,
halving the error rate to 35\%. The oracle reaches 12.85, so the remaining gap is one of
evidence recall rather than reasoning. We release the code, the prompts and the derived
claim records, and we discuss what these results imply for evidence synthesis in
sedimentology.
\end{abstract}

\begin{highlights}
\item 47 sedimentology papers converted into a graph plus a Toulmin claim layer.
\item 1{,}470 claims with 2{,}144 evidence spans; 97.5\% traceable to source text.
\item Six-condition ablation isolates graph and argument-structure contributions.
\item Closed-book answers carry factual errors in 75\% of cases.
\item Remaining gap is evidence recall, not generation (oracle +4.1 points).
\end{highlights}

\begin{keywords}
Retrieval-augmented generation \sep argument mining \sep knowledge graph \sep
sedimentology \sep evidence synthesis \sep large language models
\end{keywords}

\maketitle

\section{Introduction}\label{sec:intro}

Sedimentology is an interpretive discipline built on argument rather than on
measurement alone. A typical paper claims that a sandstone body records a
supercritical-flow chute-and-pool system, that a mudrock interval indicates weak
pedogenesis and therefore rapid accumulation, or that a set of beds was emplaced by
tsunami backwash rather than by sediment-density underflow. Each claim is supported by
a specific kind of evidence---a measured section, a facies association, a grain-size
trend, an experimentally reproduced bedform---and each is routinely contested by later
work. The result is a literature in which the same lithofacies is assigned to different
processes by different authors, and in which the evidence for a claim is often a single
figure.

This structure creates a practical problem for anyone synthesising the literature. A
keyword search returns passages that mention a term, not the claims that use it, and
not the evidence attached to those claims. A review author who wants to know ``which
mechanisms have been proposed for these beds and on what evidence'' must reconstruct
the argument from scattered paragraphs, in several papers, with no guarantee that the
competing interpretation has been found at all.

Large language models appear to offer a shortcut. Retrieval-augmented
generation (RAG) supplies passages from a corpus and asks a model to answer from
them~\citep{lewis2020rag,gao2024rag}; graph-based variants additionally retrieve
entities and relations~\citep{edge2024graphrag,guo2024lightrag}. Both operate on text
or on entities. Neither represents the argument: which sentence is the claim, which
sentences are its evidence, what the claim is qualified by, and which other paper
contradicts it. Argument mining has developed exactly these
representations~\citep{toulmin1958,lippi2016,lawrence2020}, and claim-level resources
exist for scientific text~\citep{wadden2020,dasigi2021}, but argument structure is
rarely used as a \emph{retrieval unit} in a domain RAG system, and---as far as we are
aware---has not been evaluated in a controlled ablation against graph retrieval.

This paper reports such an evaluation in sedimentology. We make four contributions.

\begin{enumerate}
\item A construction pipeline that turns a PDF corpus into two complementary
structures: an entity--relation knowledge graph, and a Toulmin claim layer in which
every claim carries evidence spans that are localised in the source text
(Section~\ref{sec:kb}).
\item A cross-paper stance layer that labels 1{,}805 claim pairs as supporting,
contradicting, refining or merely different, providing a machine-readable map of where
the literature agrees and where it conflicts.
\item A 40-question benchmark in five categories that require multi-paper synthesis,
and a six-condition protocol in which only the context window changes
(Section~\ref{sec:bench}).
\item Empirical results that separate the contributions of graph retrieval and argument
structure, and that locate the remaining error in evidence recall rather than in
generation (Section~\ref{sec:results}).
\end{enumerate}

\section{Corpus and preprocessing}\label{sec:corpus}

\subsection{Corpus}

The study corpus comprises 48 PDF files of sedimentology and stratigraphy papers and
monographs collected for a review of descriptive versus interpretive argumentation. One
file is a duplicate of another under a different filename encoding, leaving
\textbf{47 documents} published between 1949 and 2023, with approximately 1.1 million
characters of text. The corpus is deliberately heterogeneous: it contains deep-water
clastic systems (turbidites, hybrid event beds, debrites, lobe and channel
architectures), shallow-marine and tidal successions, fluvial and lacustrine records with
cyclostratigraphic interpretations, carbonate deltas, and a small number of
methodological and textbook sources. This heterogeneity is the point: the questions we
evaluate require combining evidence across subfields, and the disagreements we exploit
are between authors working on different systems.

\subsection{Text extraction and cleaning}

PDFs are converted to Markdown with an open-source layout-aware
extractor~\citep{mineru2024} that preserves headings, tables and figure captions. A
cleaning pass then removes reference lists, acknowledgements, journal boilerplate
(copyright lines, ``accepted manuscript'' stamps) and letter-spaced display headings,
and converts HTML tables to Markdown. Figure captions are deliberately retained: in
sedimentology a caption frequently carries the observational core of a claim (``Fig.~8.
Composite erosion surface bounding different laminasets'').

Cleaned documents are split into \textbf{1{,}122 chunks} with a heading-aware splitter
(1{,}200-token cap, 950-token target) that keeps tables intact and prefixes each chunk
with its document title and section path, so that a retrieved chunk remains
interpretable out of context.

\section{Knowledge base construction}\label{sec:kb}

\begin{figure*}[t]
\centering
\includegraphics[width=0.92\textwidth]{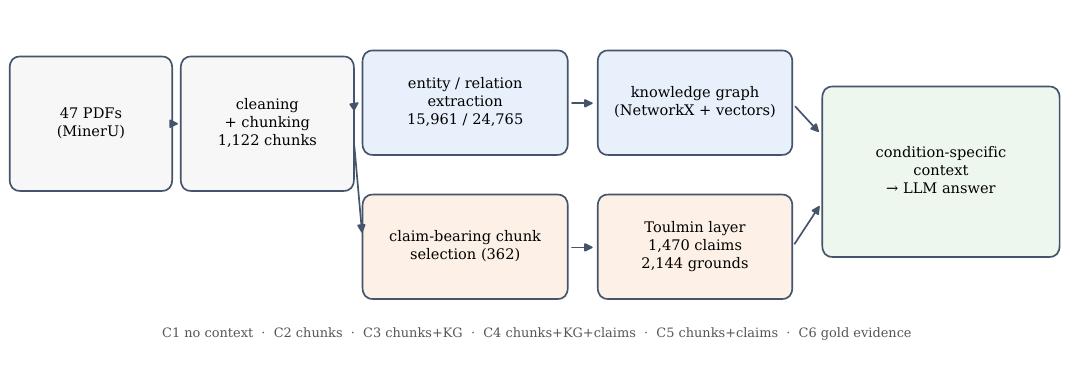}
\caption{Construction and retrieval pipeline. The graph branch and the argument branch
share the same chunks; the six evaluation conditions differ only in the context assembled
for the answer model.}
\label{fig:pipeline}
\end{figure*}

The knowledge base has two branches that share the same chunks (Fig.~\ref{fig:pipeline}).

\subsection{Entity--relation graph}

Chunks are indexed with LightRAG~1.5.8~\citep{guo2024lightrag}, which prompts a language
model to extract entities and relations and stores them in a NetworkX graph with a
vector index over entity descriptions. Extraction yields \textbf{15{,}961 entities} and
\textbf{24{,}765 relations}. Embeddings are computed with BGE-M3~\citep{chen2024bgem3}
(1{,}024 dimensions), a multilingual model chosen because our questions are posed in
Chinese while the corpus is in English.

\subsection{Toulmin claim layer}

From the 1{,}122 chunks we select \textbf{362} that are likely to carry arguments:
chunks from discussion, interpretation, conclusion or abstract sections, or chunks
containing at least four argumentative cue words (``suggest'', ``interpreted as'',
``may reflect'', ``we conclude'', and similar). Each selected chunk is sent to the model
with a Toulmin schema that asks for claims, grounds quoted from the chunk, a warrant,
qualifiers, rebuttals, a modality label, a claim type and a confidence grade.

Normalisation removes duplications, drops grounds that merely restate the claim (a
frequent failure mode: about half of the first-pass grounds), and localises the
remaining grounds in the source text. The result is \textbf{1{,}470 claims} covering all
47 documents with \textbf{2{,}144 evidence spans}; 93\% of claims have at least one
ground, 1{,}449 carry a warrant, 176 a rebuttal and 1{,}137 a qualifier
(Table~\ref{tab:claims}).

\begin{table}[t]
\caption{Composition of the argument layer.}\label{tab:claims}
\begin{tabular*}{\tblwidth}{@{}LL@{}}
\toprule
Item & Count \\
\midrule
Claims & 1{,}470 \\
Documents represented & 47 \\
Evidence spans (exact / sentence-aligned) & 2{,}090 / 21 \\
Claims with grounds & 1{,}364 (93\%) \\
Claims with warrant / rebuttal / qualifier & 1{,}449 / 176 / 1{,}137 \\
Claim types: interpretive / causal / mechanistic & 679 / 312 / 202 \\
Claim types: spatial / comparative / temporal & 93 / 76 / 71 \\
Claim types: methodological / observational & 24 / 13 \\
Modality: asserted / qualified / hypothetical & 887 / 548 / 35 \\
Confidence: A / B / C & 646 / 770 / 54 \\
Stance-labelled claim pairs & 1{,}805 \\
\quad support / contradict / refine / different & 292 / 44 / 10 / 1{,}459 \\
\bottomrule
\end{tabular*}
\end{table}

Two design decisions are worth stating explicitly because they affect how the layer can
be used.

\paragraph{Evidence is localised, interpretation is not.}
Every ground is matched back to the source text by exact or near-exact matching; 97.5\%
of grounds are located (2{,}090 exact, 21 aligned at sentence level, 33 unresolved and
marked as such). Claims and grounds can therefore be quoted with a span. Warrants, by
contrast, are reconstructions: only one of 1{,}470 warrants can be matched verbatim in
the source. We store the warrant as the model's reconstruction, tag it
\texttt{source\_based=false}, and expose a per-claim \texttt{quotable} field so that a
downstream writer cannot accidentally attribute an inferred premise to the author.

\paragraph{Stance is labelled, not inferred at query time.}
For each claim we retrieve the most similar claims from other documents by embedding
similarity and ask the model to label the pair as supporting, contradicting, refining or
different. Of 1{,}805 unique pairs, 1{,}459 are judged merely different---similar wording
about different objects---292 supporting, 44 contradictory and 10 refining. The
contradictory pairs are the material for the controversy questions below; the large
``different'' class is itself informative, because it shows that lexical similarity is a
poor proxy for comparability in this literature.

\section{Benchmark and evaluation protocol}\label{sec:bench}

\subsection{Question categories}

We designed five categories, each requiring at least two documents and at least two
claims (Table~\ref{tab:types}).

\begin{table}[t]
\caption{Question categories and their purpose. Questions are written and answered in
Chinese; examples are translated.}\label{tab:types}
\begin{tabular}{@{}p{0.09\linewidth}p{0.33\linewidth}p{0.50\linewidth}@{}}
\toprule
Type & Purpose & Example \\
\midrule
S1 & Cross-paper consensus: what do different papers agree on, and on what evidence? &
What evidence supports astronomical forcing of these cycles, and where do the papers
differ? \\
S2 & Controversy: which incompatible explanations exist for the same beds? &
Two competing mechanisms have been proposed for these sandstones; what are they and what
evidence supports each? \\
S3 & Evidence strength: which conclusions rest on independent evidence? &
Which conclusions about these bedforms rest on multi-source data and which are inferences
from morphology alone? \\
S4 & Boundary conditions: when does a criterion fail? &
Under what conditions does this diagnostic criterion break down, and which exceptions do
the authors report? \\
S5 & Cross-dimension integration: how do structure and environment criteria combine? &
How can bedform and facies criteria be combined to distinguish the two interpretations? \\
\bottomrule
\end{tabular}
\end{table}

\subsection{Question construction}

Questions are seeded from the knowledge base rather than invented, which keeps the gold
evidence defined by construction: S2 from the 44 contradiction pairs, S1 from entities
appearing in at least three documents, S3 from claim clusters whose members differ in
evidence count, S4 from claims with rebuttals or multiple qualifiers, and S5 from pairs
of a bedform/structure entity and a depositional-environment entity. A draft question is
written by a language model from the seed claims, then checked: the question is kept only
if its gold set spans at least two documents and each reference point is entailed by the
seed claims. The final set contains \textbf{40 questions}, eight per category, each with
2--6 gold documents, 2--6 gold claims and 2--5 reference points.

One lesson is worth recording. Our first version of a controversy question described the
phenomenon generically (``thick beds with antidunes and chute-and-pool structures'') while
its gold evidence concerned a specific stratigraphic interval with a specific debate. All
retrieval conditions were penalised, the oracle was not. We rewrote the question to name
the interval and re-ran that item. Benchmark items generated from claims need adversarial
checking against their own gold evidence.

\subsection{Six conditions}

All conditions use the same retriever, the same answer model and the same answer prompt;
they differ only in the context window.

\begin{itemize}
\item \textbf{C1 (closed book)}: no context; the model answers from parametric memory.
\item \textbf{C2 (chunks)}: the top-$k$ chunks from dense retrieval.
\item \textbf{C3 (chunks + graph)}: entity and relation context from the knowledge graph
plus chunks (LightRAG's \texttt{mix} mode).
\item \textbf{C4 (chunks + graph + claims)}: a two-stage procedure in which the model
first selects relevant claims from a shortlist of twelve embedding-retrieved claims, then
answers with chunks, graph context and the selected claims.
\item \textbf{C5 (chunks + claims)}: identical to C4 without graph context, isolating the
graph contribution.
\item \textbf{C6 (oracle)}: the gold claims and the chunks containing them, which
upper-bounds what any retrieval-based condition could achieve.
\end{itemize}

\subsection{Answer model and judge}

Answers are generated by a locally served 27B instruction-tuned model with an 8k context
window and thinking disabled, the same model used for extraction. The judge is a
different model (DeepSeek-V4.1-Flash), used blind, following the LLM-as-judge protocol
validated for general-purpose evaluation~\citep{zheng2023}: it is not told which condition
produced an answer and scores each answer independently on three 1--5 scales---
\emph{correctness} against the reference points, \emph{evidence} specificity and
\emph{coverage} of the question---plus a binary factual-error flag and a one-sentence
rationale. The summed score ranges from 3 to 15.

To estimate stability, 20 answers drawn with a fixed random seed were re-scored in a
fresh session. Mean absolute error is 0.21 for correctness, 0.47 for evidence and 0.11
for coverage; agreement within one point is 100\% on all three scales; the summed score
has $r=0.94$ between runs (MAE 0.79 of 15). Evidence is the noisiest dimension.

\section{Results}\label{sec:results}

\begin{table}[t]
\caption{Judge scores by condition (40 questions per condition). Correctness, evidence
and coverage are 1--5; total is their sum (3--15). The last column is the fraction of
answers containing at least one factual error.}\label{tab:main}
\begin{tabular*}{\tblwidth}{@{}Lcccccc@{}}
\toprule
Condition & Correctness & Evidence & Coverage & Total & Error rate \\
\midrule
C1 closed book & 2.27 & 1.95 & 2.48 & 6.70 & 75\% \\
C2 chunks & 2.27 & 2.58 & 2.15 & 7.00 & 60\% \\
C3 chunks + graph & 2.60 & 2.80 & 2.50 & 7.90 & 60\% \\
C4 chunks + graph + claims & 2.98 & 3.08 & 2.70 & 8.75 & 35\% \\
C5 chunks + claims & 2.80 & 2.98 & 2.65 & 8.43 & 50\% \\
C6 oracle & 4.12 & 4.30 & 4.42 & 12.85 & 17\% \\
\bottomrule
\end{tabular*}
\end{table}

\subsection{Closed-book answers are fluent and wrong}

C1 scores 6.70 with a factual error in 75\% of answers, yet its coverage (2.48) is close
to that of the retrieval conditions and its length is indistinguishable (1{,}863
characters versus 1{,}776--1{,}913). The model produces well-organised, plausible
sedimentological prose that misattributes mechanisms, invents bedform-process links and
conflates distinct debates. For a question about two competing mechanisms, C1 answered
that the debate concerned storm waves versus turbidity currents, whereas the corpus
dispute concerned tsunami backwash versus supercritical sediment-density flows. This is
the failure mode that domain RAG is meant to address, and it is invisible to length,
fluency or vocabulary-based evaluation.

\subsection{Retrieval improves evidence but not correctness}

C2 raises the evidence score from 1.95 to 2.58 but leaves correctness unchanged (2.27)
and lowers coverage (2.48 to 2.15). Answers begin to quote retrieved passages and stop
generalising; the model trades breadth for proximity to the retrieved text without
gaining accuracy.

\subsection{Graph and claims contribute separately}

\begin{figure*}[t]
\centering
\includegraphics[width=0.86\textwidth]{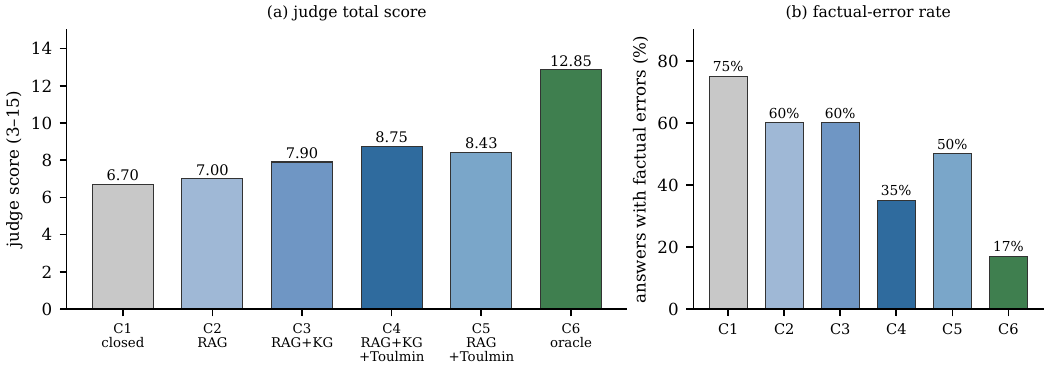}
\caption{Left: judge total score by condition. Right: fraction of answers containing at
least one factual error. The oracle gap indicates a retrieval-coverage bottleneck.}
\label{fig:scores}
\end{figure*}

Graph context (C3) raises the total by 0.90 (7.00 to 7.90) and correctness by 0.33.
Adding claims on top of the graph (C4) raises the total by a further 0.85 and cuts the
error rate from 60\% to 35\%. Removing the graph while keeping claims (C5) costs 0.32,
so the two components are complementary rather than redundant
(Table~\ref{tab:main}, Fig.~\ref{fig:scores}).

\subsection{Argument structure helps where disagreement matters}

\begin{table}[t]
\caption{Total judge score by question category.}\label{tab:bytype}
\begin{tabular*}{\tblwidth}{@{}Lcccccc@{}}
\toprule
Category & C1 & C2 & C3 & C4 & C5 & C6 \\
\midrule
S1 consensus & 6.62 & 7.88 & \textbf{9.50} & 8.88 & 8.12 & 12.88 \\
S2 controversy & 7.12 & 6.75 & 8.12 & \textbf{9.88} & 9.50 & 14.38 \\
S3 evidence strength & 5.75 & 6.88 & 7.12 & 8.00 & \textbf{8.38} & 12.50 \\
S4 boundary conditions & 7.12 & 6.50 & 7.38 & \textbf{7.62} & 7.38 & 12.25 \\
S5 cross-dimension & 6.88 & 7.00 & 7.38 & \textbf{9.38} & 8.75 & 12.25 \\
\bottomrule
\end{tabular*}
\end{table}

\begin{figure*}[t]
\centering
\includegraphics[width=0.62\textwidth]{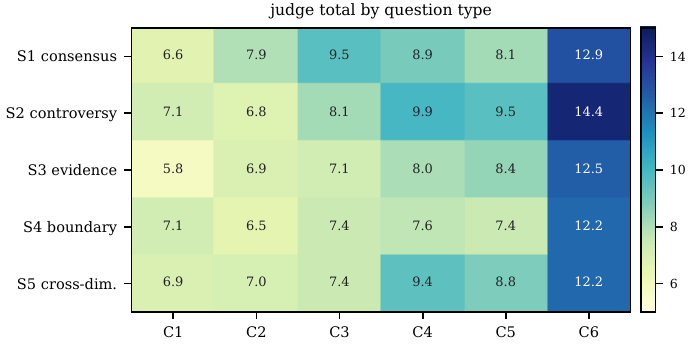}
\caption{Judge total score by question category and condition.}
\label{fig:bytype}
\end{figure*}

The advantage of C4 is concentrated in controversy (+2.76 over C1) and cross-dimension
questions (+2.50), i.e.\ exactly where the answer must combine claims from more than one
paper and keep incompatible positions apart (Table~\ref{tab:bytype},
Fig.~\ref{fig:bytype}). On consensus questions C3 beats C4 (9.50 versus 8.88): when the
task is to collect agreeing evidence, inserting claims dilutes the primary text. On
evidence-strength questions C5 is best (8.38), suggesting that graph entities are noise
when the question concerns the epistemic status of a claim rather than its subject
matter.

\subsection{The remaining error is evidence recall}

The oracle C6 reaches 12.85, 4.10 points above the best retrieval condition, with a 17\%
error rate. Supplying the evidence known to be relevant therefore closes most of the gap.
Any further improvement must come from retrieving the evidence a question requires---not
from a stronger generator, a longer prompt or more retrieved passages. In our setting the
retriever returns plausible but incomplete evidence: for multi-paper questions the gold
claims are spread over two to six documents, and top-$k$ retrieval rarely covers all of
them.

\subsection{Embedding similarity is not a substitute for judging}

A coverage metric of the kind common in RAG evaluation---match each reference point to
the most similar answer sentence under BGE-M3 and average---moves from 0.733 (C1) to
0.752 (C4), a difference of 0.019, while the judge moves 2.05 points over the same pair.
Across all 240 answers the two measures correlate at $r=0.67$. The reason is that a
closed-book answer can use the right vocabulary while asserting the wrong mechanism, and
embedding similarity rewards vocabulary. Domain RAG evaluations should therefore report
judge or expert scores, not only similarity to reference points.

\section{Discussion}\label{sec:discussion}

\subsection{What the argument layer buys}

Two effects appear consistently. First, claims carry their evidence with them: when a
claim is retrieved, the passages that support it arrive alongside, so the answer model
quotes rather than paraphrases. Second, contradictory claims can be retrieved together:
because the stance layer records which pairs conflict, the context for a controversy
question can contain both sides even when their wording is dissimilar---something a
similarity-based retriever will not do, since the two sides of a disagreement often share
little vocabulary.

The cost is also visible. Claims are a lossy compression of the source: a claim about a
measured section omits the section, and for consensus questions the primary text is
better. Our results suggest a routing rule rather than a universal replacement: use
claims when the question asks for positions, evidence or disagreement; use text when it
asks for a synthesis of agreeing observations.

\subsection{Implications for sedimentological practice}

Three uses seem plausible. First, systematic reviews: a claim layer with localised
evidence spans and stance labels is a machine-readable map of what a body of literature
asserts, what supports it and where it conflicts, which is the input a review author
needs before writing. Second, hypothesis generation: the contradictory pairs we extract
are candidate research questions, and the ``different'' pairs are a warning that lexical
similarity is not comparability. Third, teaching and quality control: the distribution of
qualifiers and rebuttals across a corpus is a measure of how hedged a literature is, and
the fraction of claims whose grounds are inferred rather than observed is a measure of
interpretive load.

None of this replaces reading a paper. The layer is a finding aid whose evidence spans
are traceable; its warrants are reconstructions and are marked as such.

\subsection{Limitations}

The corpus covers one domain and 47 documents, and the benchmark has 40 questions with
eight per category, which supports directional but not fine-grained conclusions. The
judge is a language model; its re-rating stability is high, but it has not been
calibrated against expert sedimentologists, and a human-scoring interface is provided
with the artifacts for that purpose. The claim layer is extracted from 32\% of chunks, so
claims in unselected chunks are invisible to C4 and C5, which biases those conditions
towards argument-dense sections. Extraction is performed by a single model without a
second annotator, so we report span-localisation rates rather than inter-annotator
agreement. Finally, the source PDFs cannot be redistributed; we release code, prompts,
derived claim records with spans, and the list of sources.

\section{Conclusions}

We built a knowledge base for sedimentology that stores both entity-level knowledge and
an argument layer of Toulmin-style claims with localised evidence spans and cross-paper
stance labels, and we evaluated it with a six-condition protocol in which only the
context window changes. Closed-book language-model answers were fluent but contained
factual errors in three quarters of cases. Adding a graph and adding claims each improved
the judged score by about 0.9 points of 15 and together halved the error rate, with the
argument layer contributing most on controversy and cross-dimension questions. An oracle
condition remained 4.1 points ahead, locating the bottleneck in evidence recall rather
than in generation. For a discipline whose literature is argumentative, representing the
arguments explicitly is a modest but real gain---and measuring it requires judging
answers, not measuring their similarity to reference points.

\section*{Data availability}

The source PDFs are not redistributable. The code, prompts, derived claim records with
evidence spans, stance labels, and the benchmark questions with gold claim identifiers
are available from the corresponding author on reasonable request and will be deposited
in a public repository upon acceptance.

\section*{Declaration of competing interest}

The authors declare that they have no known competing financial interests or personal
relationships that could have appeared to influence the work reported in this paper.

\printcredits

\bibliographystyle{cas-model2-names}
\bibliography{refs}

@inproceedings{lewis2020rag,
  title = {Retrieval-Augmented Generation for Knowledge-Intensive {NLP} Tasks},
  author = {Lewis, Patrick and Perez, Ethan and Piktus, Aleksandra and Petroni, Fabio and Karpukhin, Vladimir and Goyal, Naman and K{\"u}ttler, Heinrich and Lewis, Mike and Yih, Wen-tau and Rockt{\"a}schel, Tim and Riedel, Sebastian and Kiela, Douwe},
  booktitle = {Advances in Neural Information Processing Systems (NeurIPS)},
  pages = {9459--9474},
  year = {2020}
}

@article{gao2024rag,
  title = {Retrieval-Augmented Generation for Large Language Models: A Survey},
  author = {Gao, Yunfan and Xiong, Yun and Gao, Xinyu and Jia, Kangxiang and Pan, Jinliu and Bi, Yuxi and Dai, Yi and Sun, Jiawei and Wang, Meng and Wang, Haofen},
  journal = {arXiv preprint arXiv:2312.10997},
  year = {2024}
}

@article{edge2024graphrag,
  title = {From Local to Global: A Graph {RAG} Approach to Query-Focused Summarization},
  author = {Edge, Darren and Trinh, Ha and Cheng, Newman and Bradley, Joshua and Chao, Alex and Mody, Apurva and Truitt, Steven and Metropolitansky, Dasha and Ness, Robert Osazuwa and Larson, Jonathan},
  journal = {arXiv preprint arXiv:2404.16130},
  year = {2024}
}

@article{guo2024lightrag,
  title = {{LightRAG}: Simple and Fast Retrieval-Augmented Generation},
  author = {Guo, Zirui and Xia, Lianghao and Yu, Yanhua and Ao, Tu and Huang, Chao},
  journal = {arXiv preprint arXiv:2410.05779},
  year = {2024}
}

@book{toulmin1958,
  title = {The Uses of Argument},
  author = {Toulmin, Stephen E.},
  publisher = {Cambridge University Press},
  address = {Cambridge},
  year = {1958}
}

@article{lippi2016,
  title = {Argumentation Mining: State of the Art and Emerging Trends},
  author = {Lippi, Marco and Torroni, Paolo},
  journal = {ACM Transactions on Internet Technology},
  volume = {16},
  number = {2},
  pages = {10:1--10:25},
  year = {2016}
}

@article{lawrence2020,
  title = {Argument Mining: A Survey},
  author = {Lawrence, John and Reed, Chris},
  journal = {Computational Linguistics},
  volume = {45},
  number = {4},
  pages = {765--818},
  year = {2020}
}

@inproceedings{wadden2020,
  title = {Fact or Fiction: Verifying Scientific Claims},
  author = {Wadden, David and Lin, Shanchuan and Lo, Kyle and Wang, Lucy Lu and van Zuylen, Madeleine and Cohan, Arman and Hajishirzi, Hannaneh},
  booktitle = {Proceedings of EMNLP},
  pages = {7534--7550},
  year = {2020}
}

@inproceedings{dasigi2021,
  title = {A Dataset of Information-Seeking Questions and Answers Anchored in Research Papers},
  author = {Dasigi, Pradeep and Lo, Kyle and Beltagy, Iz and Cohan, Arman and Smith, Noah A. and Gardner, Matt},
  booktitle = {Proceedings of NAACL-HLT},
  pages = {4599--4610},
  year = {2021}
}

@inproceedings{zheng2023,
  title = {Judging {LLM}-as-a-Judge with {MT-Bench} and {Chatbot Arena}},
  author = {Zheng, Lianmin and Chiang, Wei-Lin and Sheng, Ying and Zhuang, Siyuan and Wu, Zhanghao and Zhuang, Yonghao and Lin, Zi and Li, Zhuohan and Li, Dacheng and Xing, Eric P. and Zhang, Hao and Gonzalez, Joseph E. and Stoica, Ion},
  booktitle = {Advances in Neural Information Processing Systems (NeurIPS), Datasets and Benchmarks Track},
  year = {2023}
}

@article{chen2024bgem3,
  title = {{BGE M3-Embedding}: Multi-Lingual, Multi-Functionality, Multi-Granularity Text Embeddings Through Self-Knowledge Distillation},
  author = {Chen, Jianlv and Xiao, Shitao and Zhang, Peitian and Luo, Kun and Lian, Defu and Liu, Zheng},
  journal = {arXiv preprint arXiv:2402.03216},
  year = {2024}
}

@misc{mineru2024,
  title = {{MinerU}: An Open-Source Solution for Precise Document Content Extraction},
  author = {{OpenDataLab}},
  howpublished = {arXiv:2409.18839},
  year = {2024}
}

@article{ji2023survey,
  title = {Survey of Hallucination in Natural Language Generation},
  author = {Ji, Ziwei and Lee, Nayeon and Frieske, Rita and Yu, Tiezheng and Su, Dan and Xu, Yan and Ishii, Etsuko and Bang, Yejin and Madotto, Andrea and Fung, Pascale},
  journal = {ACM Computing Surveys},
  volume = {55},
  number = {12},
  pages = {1--38},
  year = {2023}
}

\end{document}